\documentclass[10pt,twocolumn,letterpaper]{article}

 \usepackage{cvpr}              % To produce the CAMERA-READY version
\definecolor{cvprblue}{rgb}{0.21,0.49,0.74}
\usepackage[pagebackref,breaklinks,colorlinks,allcolors=cvprblue]{hyperref}

\def\confName{CVPR}
\def\confYear{2025}
\usepackage{booktabs}       % professional-quality tables
\usepackage{amsfonts}       % blackboard math symbols
\usepackage{nicefrac}       % compact symbols for 1/2, etc.
\usepackage{microtype}      % microtypography
\usepackage{xcolor}         % colors
\usepackage{comment}
\usepackage{booktabs} % for professional tables
\usepackage{resizegather}
\usepackage{algorithm}
\usepackage{algorithmic}
\usepackage{amsmath}
\usepackage{amssymb}
\usepackage{mathtools}
\usepackage{amsthm}
\usepackage{graphicx}
\usepackage{caption}
\usepackage{bbold}
\usepackage{multirow}
\usepackage{subcaption}

\def\Bepsilon{{\boldsymbol{\epsilon}}}

\newcommand{\sd}[1]{\ensuremath{_{(#1)}}}   % standard deviation as subscript
\newcommand{\bsd}[2]{\textbf{#1}\sd{#2}}    % bold value with std
\newcommand{\lcl}{\lambda_{\mathrm{cl}}}
\newcommand{\lcont}{\lambda_{\mathrm{cont}}}
\newcommand{\Lcont}{\mathcal{L}_{\mathrm{cont}}}
\newcommand{\Lcl}{\mathcal{L}_{\mathrm{cl}}}

\title{Reciprocal Label Diffusion for Learning with Noisy Labels}

\author{Marzi Heidari$^1$, \quad Yuhong Guo$^{1,2}$ \\
\textsuperscript{1}School of Computer Science, Carleton University, Ottawa, Canada\\
\textsuperscript{2}Canada CIFAR AI Chair, Amii, Canada
}

\begin{document}

\maketitle

\begin{abstract}
Deep neural networks are susceptible to overfitting noisy labels, resulting in poor generalization. We propose Reciprocal Label Diffusion (RLD), a novel framework that leverages a mutual guidance mechanism between a label 
diffusion model and a prediction model to effectively learn from noisy labels. In RLD, the diffusion model is guided by the 
	outputs of the prediction model to denoise corrupted labels through a forward and reverse diffusion process in the logit space, thus modeling and correcting label noise with standard diffusion distributions
	while enforcing instance-dependency. 
	In turn, the prediction model is refined using the denoised labels produced by the diffusion model, enhancing its learning of accurate representations. This reciprocal interaction enables both models to iteratively enhance each other. To further improve robustness to label noise, we incorporate a contrastive denoising loss that enforces consistency across different data augmentations. Experimental results on benchmark datasets demonstrate that our approach outperforms state-of-the-art methods, achieving significant improvements in classification accuracy under various noise conditions. Our framework provides a robust solution for learning with noisy labels by exploiting the reciprocal interplay between diffusion and prediction models.
\end{abstract}

\section{Introduction}

Deep neural networks (DNNs) have achieved remarkable success across various domains, including computer vision~\cite{russakovsky2015imagenet,he2016deep}, natural language processing~\cite{kenton2019bert}, and speech recognition~\cite{hinton2012deep}. This success is largely attributed to their ability to learn complex patterns from large-scale labeled datasets. However, acquiring perfectly labeled data is often impractical due to the high cost and human effort required for annotation. Consequently, real-world datasets frequently contain noisy labels, where the assigned labels are incorrect or misleading~\cite{zhang2021understanding}.

Noisy labels pose a significant challenge for DNNs because they tend to overfit the noise, leading to degraded generalization performance~\cite{zhang2021understanding}. The susceptibility of DNNs to memorize random labels~\cite{zhang2021understandingdeep} exacerbates this issue, making it crucial to develop methods that are robust to label noise. Existing approaches to address noisy labels can be broadly categorized into sample selection like MentorNet~\cite{jiang2018mentornet} and  Co-teaching~\cite{han2020robust}, which aim to identify clean samples from noisy datasets to train the model, reweighting techniques like the study by \citet{liu2015classification} which adjust the contribution of each sample during training, regularization methods like  Nested Dropout~\cite{chen2021boosting} and Mixup~\cite{zhang2017mixup}, and semi-supervised learning strategies like DivideMix~\cite{lidividemix} which models loss distributions using Gaussian Mixture Models to distinguish between clean and noisy samples, treating the latter as unlabeled and applying SSL techniques.

Despite the progress, handling instance-dependent noise (IDN), where the probability of a label being noisy varies with the instance features, remains challenging~\cite{yao2021instance}. In real-world scenarios, noise is often instance-dependent, making it difficult to separate hard samples from mislabeled ones. Methods like CleanNet~\cite{lee2018cleannet} learn to assess label correctness using a small clean validation set, while Pseudo-Label Correction (PLC)~\cite{zhang2021learning} refines labels by leveraging model predictions during training. LongReMix~\cite{cordeiro2023longremix} combines SSL with data augmentation to effectively handle IDN.
However, most existing approaches primarily focus on identifying or reweighting samples
and ignore the potential of modeling the label corruption process itself to recover clean labels,
which limits their capacity of disentangling complex noise patterns 
and reduces their effectiveness in practical applications.

In this paper, we propose Reciprocal Label Diffusion (RLD), a novel framework that leverages a mutual guidance mechanism between a label 
diffusion model and a prediction model to effectively learn from noisy labels. Diffusion models~\cite{sohl2015deep,ho2020denoising} have emerged as powerful generative models capable of modeling complex data distributions. We harness this capability by modeling both the corruption and recovery processes of labels in the logit space. In RLD, the diffusion model is guided by the outputs of the prediction model to denoise corrupted labels through a forward and reverse diffusion process, thus modeling and correcting label noise with standard diffusion distributions
while enforcing instance-dependency of the noise prediction. 
Subsequently,
the prediction model is refined using the denoised labels produced by the diffusion model, enhancing its ability to learn accurate representations. This reciprocal interaction enables both models to iteratively enhance each other, effectively mitigating the adverse effects of noisy labels.
Furthermore, we incorporate a contrastive denoising loss inspired by contrastive learning~\cite{chen2020simple} to enforce consistency across different data augmentations. This loss enhances the model's robustness to noise and improves its discriminative capability.
Our main contributions are summarized as follows:
\begin{itemize}
    \item We introduce a novel framework, Reciprocal Label Diffusion (RLD), which leverages a mutual guidance mechanism between a label diffusion model and a prediction model to effectively learn from noisy labels.
    \item 
We propose a prediction guided label diffusion process in the logit space, 
		where the diffusion model 
		is guided by the output of the prediction model to denoise soft labels 
		through their logits.
    \item We design a contrastive denoising loss to enforce consistency across different data augmentations, enhancing the diffusion model's robustness to label noise.
    \item We demonstrate through extensive experiments on benchmark datasets that our method outperforms existing state-of-the-art approaches, 
achieving substantial prediction improvements under various noise conditions.
\end{itemize}

\section{Related Work}
\subsection{Learning with Noisy Labels}
Deep neural networks (DNNs) are prone to overfitting noisy labels due to their capacity to memorize random data~\cite{zhang2021understanding}, leading to poor generalization on clean test sets. To tackle this issue, various methods have been proposed, which we categorize into general approaches for label noise and those specifically addressing instance-dependent noise (IDN).

\paragraph{General Approaches for Learning with Label Noise}
One common strategy is sample selection, aiming to identify and utilize clean-label samples from noisy datasets. MentorNet~\cite{jiang2018mentornet} trains a teacher network to provide curriculum guidance by selecting reliable samples based on loss values. Co-teaching~\cite{han2020robust} involves two networks teaching each other by exchanging small-loss samples, reducing the impact of noisy labels. Decoupling~\cite{malach2017decoupling} updates model parameters only when two classifiers disagree on predictions, further mitigating noise effects.
Reweighting methods constitute another category of techniques which
adjust the influence of each sample during training.
For example,
\citet{liu2015classification} propose reweighting samples based on estimated noise rates, enhancing robustness. 
In addition, 
data augmentation techniques like Mixup~\cite{zhang2017mixup} blend input data and labels, regularizing models and diminishing sensitivity to label noise.
Regularization approaches such as Nested Dropout~\cite{chen2021boosting} combine dropout with curriculum learning, gradually increasing sample difficulty to improve learning under noise. SELFIE ~\cite{song2019selfie} iteratively identifies trustworthy samples and corrects mislabeled ones based on model confidence.
Semi-supervised learning (SSL) has also been integrated to handle label noise effectively. 
In particular, 
DivideMix~\cite{lidividemix} models loss distributions using Gaussian Mixture Models to distinguish between clean and noisy samples, treating the latter as unlabeled and applying SSL techniques.

\paragraph{Methods for Instance-Dependent Label Noise}
In real-world scenarios, label
noise is often instance-dependent, where the probability of a label being noisy varies with the instance features. This complexity makes it challenging to separate hard samples from mislabeled ones.
\citet{yao2021instance} introduced a causal framework to model IDN but faced limitations due to reliance on co-teaching, which can accumulate errors when clean sample identification is not perfect. To overcome this, CleanNet~\cite{lee2018cleannet} learns to assess label correctness using a small clean validation set, assisting in correcting noisy labels.
Pseudo-Label Correction (PLC)~\cite{zhang2021learning} refines labels by leveraging model predictions during training, improving robustness to IDN. LongReMix~\cite{cordeiro2023longremix} extends SSL methods by combining consistency regularization with data augmentation to handle IDN effectively.
Adaptive reweighting schemes like BARE~\cite{patel2023adaptive} adjust sample weights based on their likelihood of being clean, addressing cumulative errors in sample selection under IDN. 
In addition, 
SSR~\cite{li2024sure} utilizes statistical estimations of noise rates to correct labels, enhancing performance.

%%%%%%%%%%%%%%%%%%%%%%%%%%%%%%%%%%%%%%%%%%%%%%%%%%
\begin{figure*}[t]
  \centering
 \includegraphics[scale=1]{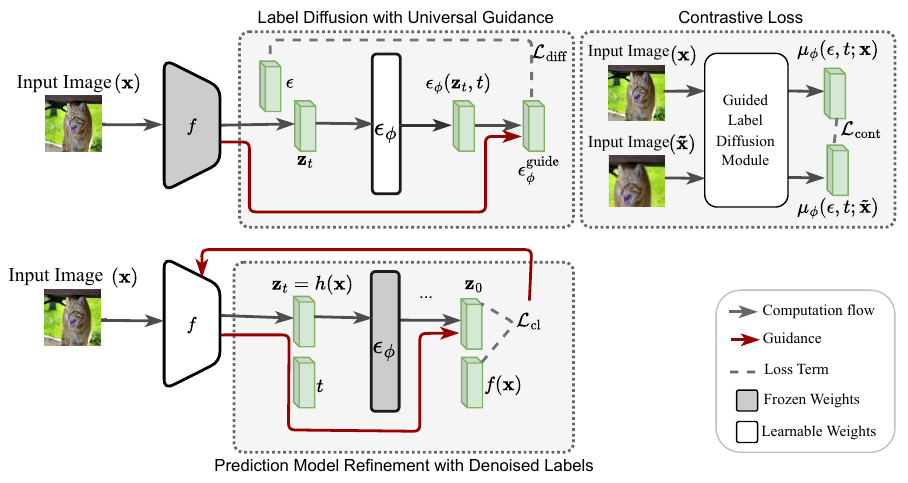} 
 	 \caption{\textbf{Overview of the Reciprocal Label Diffusion (RLD) Framework.} The RLD framework consists of a universally guided label diffusion model $\epsilon_\phi$ and a label-denoising guided prediction model $f_\theta$, which iteratively refine each other through reciprocal learning. The diffusion model leverages universal guidance from the prediction model, aligning denoising with statistical accuracy using $\mathcal{L}_{\text{diff}}$, while the prediction model is updated with the denoised labels. The classification loss $ \mathcal{L}_{\text{cl}} $ refines predictions based on denoised labels, establishing a synergistic feedback loop between models. A contrastive loss $\mathcal{L}_{\text{cont}} $ further strengthens robustness by enforcing consistency across augmentations.}
   \label{fig:approach}
\vskip -0.2in
\end{figure*}
%%%%%%%%%%%%%%%%%%%%%%%%%%%%%%%%%%%%%%%%%%%%%%%%%%

\subsection{Diffusion Models}

\paragraph{Diffusion Probabilistic Models}Diffusion models have gained significant attention as a powerful class of generative models capable of producing high-quality data samples. Originally introduced by~\citet{sohl2015deep}, these models define a Markov chain that progressively adds Gaussian noise to data (forward process) and then learns to reverse this noising process to generate new data samples (reverse process).
\citet{ho2020denoising} revitalized diffusion models by proposing Denoising Diffusion Probabilistic Models (DDPM), which simplified the training objective and demonstrated state-of-the-art image generation results. 
\citet{nichol2021improved} further improved upon DDPMs by optimizing the noise schedule and introducing variational bounds, enhancing sample quality and reducing training time.
Score-based generative models, introduced by~\citet{song2019generative}, unify diffusion models with score matching, enabling the use of stochastic differential equations to model the data generation process~\cite{song2021score}. These advancements have established diffusion models as a leading approach in generative modeling, outperforming methods like Generative Adversarial Networks (GANs)~\cite{dhariwal2021diffusion}.

\paragraph{Guidance Techniques in Diffusion Models}

Guidance methods are crucial for controlling and improving the sample quality of diffusion models, especially for conditional generation tasks. Several guidance techniques have been proposed to steer the generative process toward desired attributes.
\citet{dhariwal2021diffusion} proposed to integrate external classifiers as guidance.
It uses the gradients from a pretrained classifier to adjust the denoising steps, effectively conditioning the generation on class labels. While this approach enhances sample fidelity and diversity, it requires training an additional classifier, increasing computational complexity.
\citet{ho2021classifier} introduced classifier-free guidance. This technique trains the diffusion model jointly on conditional and unconditional objectives by randomly dropping conditioning information during training. At inference time, guidance is applied by extrapolating between the conditional and unconditional predictions, achieving conditional generation without a separate classifier and reducing computational overhead.
Universal guidance~\cite{bansal2024universal} leverages the 
denoised instance to guide the diffusion process, contrasting with classifier guidance that relies on the classification of the noisy instance. This approach potentially avoids suboptimal guidance, as classifiers pre-trained on clean instances may underperform when applied to noisy samples. Moreover, universal guidance extends the flexibility of guidance methods by allowing the integration of various guidance signals without retraining the diffusion model.

%%%%%%%%%%%%%%%%%%%%%%%%%%%%%%%%%%%%%%%%%%%%%%%%%
\section{Method}
We consider the problem of learning prediction models from a 
classification dataset 
$\mathcal{D} = \{ (\mathbf{x}_i, \widehat{\mathbf{y}}_i) \}_{i=1}^N$ with label noise, 
where $\mathbf{x}_i \in \mathcal{X}$ denotes an input sample and 
$\widehat{\mathbf{y}}_i \in \mathcal{Y}$ is the corresponding observed label vector, 
which may be a noisy version of the 
unknown true label vector $\mathbf{y}_i$. 
The goal is to learn a good prediction model 
$f_\theta: \mathcal{X} \rightarrow \mathcal{Y}$
parameterized by $\theta$ by simultaneously denoising the observed noisy labels.

In this section, we present our proposed approach, Reciprocal Label Diffusion (RLD), to address the challenge of learning from noisy labels through a novel diffusion-based framework, featuring reciprocal guidance between a diffusion model and a prediction model. 
The overall framework of RLD is illustrated in Figure~\ref{fig:approach}.
It consists of two main components: a universally guided label diffusion model and 
a label-denoising guided prediction model, 
which iteratively reinforce each other in a reciprocal learning process.
Additionally, a novel contrastive diffusion loss is introduced to increase the diffusion model's 
robustness to label noise. This loss encourages representations of different augmentations of the same input to align closely while distinguishing them from other inputs.
The label diffusion model leverages outputs from the prediction model via a universal guidance mechanism, steering the denoising process toward statistically accurate labels based on the prediction model’s current understanding of the data.
In return, the prediction model is refined using the denoised labels generated by the diffusion model. The improved prediction model then provides enhanced guidance to the diffusion model in subsequent iterations.
The RLD framework establishes a synergistic loop where the diffusion and prediction models guide each other, collaboratively denoising labels and refining predictions.
Its details are elaborated in the following sections.
%
 
%%%%%%%%%%%%%%%%%%%%%%%%%%%%%%%%%%%%%%%%%%%%%%%%%%%%%%%%%%%%%%%%%%%%%%%%%%
\subsection{Label Diffusion with Universal Guidance}
Diffusion models have been established as a leading approach for generating high quality
data samples. A diffusion model comprises two primary processes:
the forward process and the reverse process, each modeled as a Markov chain 
defined by Gaussian distributions. 
The forward process, i.e., the diffusion process, gradually adds Gaussian noise 
at each time step, starting from an initial sample that assumed to be clean, 
while the reverse diffusion process is an iterative denoising procedure
that recovers clean samples. 

In this approach, we propose to denoise the noisy labels and recover clean labels 
by learning a label diffusion model. 
In particular, we aim to denoise each observed label vector $\widehat{\mathbf{y}}_i$
to approximate the underlying true label vector $\mathbf{y}_i$.
However, due to the probability distribution constraints in the label space
such that each label vector should have nonnegative values that sum to 1,
it is infeasible to directly deploy standard diffusion operations 
that rely on Gaussian distributions. 
To address this problem, our label diffusion model is designed to operate 
in the logit space of label vectors.
To facilitate operations in this space,
instead of directly using the observed label vectors $\{\widehat{\mathbf{y}}_i\}_{i=1}^N$
from the training data $\mathcal{D}$, 
we use the logits of the predicted soft label vectors from the prediction model $f_\theta$
initially trained on $\mathcal{D}$
as inputs for the label diffusion model. 
Specifically, the inputs in the logit space
are produced by a logit function $h_\theta$,
which is defined as the backbone part of the prediction model $f_\theta$ 
before the softmax activation:
\begin{equation}
\label{eq:logits}
	\mathbf{z}_0 = h_\theta(\mathbf{x}) = \operatorname{logit}(f_\theta(\mathbf{x})) 
\end{equation}
where $ \operatorname{logit}(\cdot)$ extracts the outputs of the 
linear prediction layer of $f_\theta$ before applying the softmax activation. 
In other word $f_\theta(\mathbf{x})=\text{softmax}(h_{\theta}(\mathbf{x}))$.

Modeling the diffusion process in the logit space maintains the standard diffusion operations,
while preserving the relative relationships between classes, 
which is beneficial for classification tasks. 
This approach allows the model to 
learn how to recover clean labels from different noise levels, improving its robustness to label noise.
To simulate varying levels of label noise, we define a forward diffusion process that progressively corrupts the input logits by adding Gaussian noise over $t$ time steps:
\begin{equation}
\label{eq:forward_diffusion}
	\mathbf{z}_t = \sqrt{\bar{\alpha}_t} \, h_{{\theta}}(\mathbf{x}) + \sqrt{1 - \bar{\alpha}_t} \, {\Bepsilon},
\end{equation}
where $\alpha_t \in (0,1) $ controls the variance of the noise at each step $t$
such that $\bar{\alpha}_t=\prod_{i=1}^t\alpha_i$~\cite{ho2020denoising}, 
and $ \Bepsilon \sim \mathcal{N}(\mathbf{0}, \mathbf{I}) $ is Gaussian noise. 
This process progressively corrupts the logits, simulating different levels of label noise.
Following the standard diffusion models~\cite{ho2020denoising}, 
a denoising network  
$\epsilon_\phi(\mathbf{z}_t, t)$ parameterized by $\phi$ 
can be learned to predict the noise added in $\mathbf{z}_t$ during the forward process,
and deployed for reverse diffusion---i.e., label denoising. 
However, simply predicting the added noise
is insufficient for the goal of supporting prediction model learning.
To enforce the instance-dependency of the label diffusion process 
and incorporate the statistical prediction information, 
we propose to incorporate the outputs of the prediction model for label diffusion training
as external guidance. 
Specifically, inspired by~\citet{bansal2024universal},  
we propose to deploy a universal guidance that works on denoised label logits. 
The universal guidance function is defined as: 
\begin{equation}
\label{eq:guidance_loss}
\ell\left( \widehat{\mathbf{y}}_0, f_\theta(\mathbf{x}) \right) = \left\| \operatorname{softmax}(\widehat{\mathbf{z}}_0) - f_\theta(\mathbf{x}) \right\|^2,
\end{equation}
where $ \widehat{\mathbf{y}}_0 = \operatorname{softmax}(\widehat{\mathbf{z}}_0) $ 
denotes the estimated clean label vector computed from $\widehat{\mathbf{z}}_0$,
while $\widehat{\mathbf{z}}_0$ is the estimated denoised logits at the time step 0
of the reverse diffusion process and is computed as:
\begin{equation}
\label{eq:denoised_logits}
	\widehat{\mathbf{z}}_0 = \frac{1}{\sqrt{\bar{\alpha}_t}}
	\left(\mathbf{z}_t - \sqrt{1 - \bar{\alpha}_t} \, \epsilon_\phi(\mathbf{z}_t, t)\right).
\end{equation}
Hence $\widehat{\mathbf{z}}_0$ as well as $\widehat{\mathbf{y}}_0$ can be treated as 
functions of $\mathbf{z}_t$.

In the reverse diffusion process of label diffusion, 
we modify the noise prediction function by incorporating 
the gradient of the universal guidance function with respect to the noisy logits $ \mathbf{z}_t$
and obtain the following guided denoising function:
\begin{equation}
\label{eq:diff_loss}
\epsilon_\phi^{\text{guide}}(\Bepsilon, t, \mathbf{x}) = \epsilon_\phi(\mathbf{z}_t, t) + s(t) \cdot \nabla_{\mathbf{z}_t} \ell\left(\widehat{\mathbf{y}}_0, f_\theta(\mathbf{x}) \right),
\end{equation}
where $ s(t) $ is a time-dependent scaling factor controlling the strength of the guidance. 
By incorporating the gradient of the prediction based guidance, 
we steer the denoising process toward solutions that are not only plausible 
under the diffusion distributions but also better aligned with the current prediction model.
This integration helps improve the correction of noisy labels 
by leveraging additional information from the input images $\{\mathbf{x}_i\}_{i=1}^N$. 

To train the denoising network effectively, 
we deploy the following diffusion loss with the guided denoising predictions:
\begin{equation}
\label{eq:denoising_loss}
\!\!\!
	\mathcal{L}_{\text{diff}}(\phi) \!=\! \mathbb{E}_{\mathbf{x} \in \mathcal{D}, t\sim[0:T], \Bepsilon\in\mathcal{N}(\mathbf{0},\mathbf{I})} 
	\!\left[\! \left\| \epsilon_\phi^{\text{guide}}(\Bepsilon, t, \mathbf{x})\! -\! \Bepsilon \right\|^2 \!\right]\!,
\end{equation}
where $ \Bepsilon$ is the sampled target noise added during the forward diffusion process. 
This loss enforces the denoising network to be learned in an instance-dependent manner,
encouraging the reverse label diffusion process to be statistically prediction consistent
with the input image features. 
%

%%%%%%%%%%%%%%%%%%%%%%%%%%%%%%%%%%%%%%%%%%%%%%%%%%%%%%%%%%%%%%%%%%%%%%%%%%
\subsection{Enhancement with Contrastive Diffusion Loss}
To further enhance the robustness and generalizability of the instance-dependent 
label diffusion model
across various levels of noise and variations in the data,
we devise a contrastive diffusion loss to enforce diffusion consistency across 
different variations of the same input instance $\mathbf{x}$.

In the reverse diffusion process, the conditional distribution of the logits at each time step $t$,
$ p_{\phi}(\mathbf{z}_{t-1} | \mathbf{z}_t)$,
is modeled as a Gaussian distribution 
$\mathcal{N}(\mathbf{z}_{t-1}; \mathbf{\mu}_{\phi}(\epsilon, t;\mathbf{x}), \sigma_t^2\mathbf{I})$, 
where the mean vector $\mathbf{\mu}_\phi(\mathbf{\epsilon}, t; \mathbf{x})$ is computed through
the guided denoising network $\phi$:
\begin{equation}
\label{eq:mu}
\mathbf{\mu}_\phi({\Bepsilon}, t; \mathbf{x}) 
= \frac{1}{\sqrt{\alpha_t}} \left( \mathbf{z}_t - \frac{1-\alpha_t}{\sqrt{1 - \bar{\alpha}_t}} \, \epsilon_\phi^{\text{guide}}({\Bepsilon}, t, \mathbf{x}) \right),
\end{equation}
where, as previously introduced, $\bar{\alpha}_t = \prod_{i=1}^{t} \alpha_i$ 
and each $\alpha_i$
is a variance schedule hyperparameters at time step $t$ in standard diffusion models;
$\mathbf{z}_t$ can be computed through Eq.(\ref{eq:logits}).
As the label denoising process in reverse diffusion is characterized by 
a sequence of denoising steps with $t\in\{T,\cdots 1\}$ 
defined by the Gaussian distributions above, 
it is critical to ensure the robustness of each denoising step. 

To this end, we propose a contrastive diffusion loss to enhance the diffusion model
by enforcing the mean vectors of the Gaussian distributions at each reverse diffusion time step $t$
to be relatively similar for variations of the same instance $\mathbf{x}$.
Specifically, let $\tilde{\mathbf{x}} $ denote an augmented variation of $\mathbf{x}$.
We define the contrastive diffusion loss as follows:
\begin{equation}
\begin{split}
\mathcal{L}_{\text{cont}}(\phi) =& -\mathbb{E}_{\mathbf{x}_i \in \mathcal{D}, t\sim[0:T], \Bepsilon\in\mathcal{N}(\mathbf{0},\mathbf{I})}\\ 
&\!\!\!\!\!\!\!\!\!\!\!\!\!\!\!\!\!\!\!
	\Biggl[ 
	\log \Biggl(\! \frac{ \exp\left( \operatorname{sim}_{\mu_\phi}({\Bepsilon}, t, \mathbf{x}_i, \tilde{\mathbf{x}}_i)) / \tau \right) }
	{\sum_{j=1}^{N} \mathbb{1}_{[i \neq j]} \exp\left( \operatorname{sim}_{{\mu}_\phi}({\Bepsilon}, t, \mathbf{x}_i,  \mathbf{x}_j  ) / \tau \right) } \!\Biggr)\! \Biggr],
\end{split}
\label{eq:contrastive_loss}
\end{equation}
where 
$ \tau $ is a temperature hyperparameter controlling the sharpness of the similarity distribution, 
and $ \mathbb{1}_{[i \neq j]} $ is an indicator function equal to 1 when $ i \neq j $ and 0 otherwise;
$\operatorname{sim}_{{\mu}_\phi}({\Bepsilon}, t, \mathbf{x}, \tilde{\mathbf{x}})$ 
is a cosine similarity function defined as:
\begin{align}
	\operatorname{sim}_{{\mu}_\phi}({\Bepsilon}, t, \mathbf{x}, \tilde{\mathbf{x}}) = 
	\operatorname{cosine}\left(\mathbf{\mu}_\phi({\Bepsilon}, t; \mathbf{x}), \mathbf{\mu}_\phi({\Bepsilon}, t; \tilde{\mathbf{x}}) \right).
\end{align}

By treating the denoised logits of labels as high-level representations of the corresponding data points,
the intuition behind this contrastive loss is to encourage the representations for different views (or variations)
of the same data point to be relatively similar, while distinguishing them from representations of other data points.
This enables the model to better capture the intrinsic structure of the data in logit space, enhancing informative label denoising.
From the label denoising perspective, this contrastive loss ensures that the 
universally guided reverse diffusion steps produce
consistent outputs across different variations of the same input data points,
while distinguishing them from those of other data points.
This approach
enforces label denoising to be both instance-dependency (i.e., instance-informative)
and robust to random noise and variations. 
%

%%%%%%%%%%%%%%%%%%%%%%%%%%%%%%%%%%%%%%%%%%%%%%%%%%%%%%%%%%%%%%%%%
\subsection{Prediction Model Refinement with Denoised Labels}
Given a trained label diffusion model $\epsilon_\phi$, 
the noisy labels predicted from the current prediction model $f_\theta$
can be denoised through the reverse diffusion process. 
Specifically, we can 
start the reverse process at a random time step $t$ 
using the logits from the prediction model: $ \mathbf{z}_{t} = h_\theta(\mathbf{x})$. 
Then from time step $t$ to time step $1$, we iteratively denoise the logits using the guided denoising
network $\epsilon_\phi^{\text{guide}}$, following the standard Markov decision process characterized 
by $ p_{\phi}(\mathbf{z}_{t-1} | \mathbf{z}_t)$.
Specifically, at each time-step $t$, we estimate the denoised logits for 
the next time step as the most likely sample---the mean of the Gaussian distribution of $ p_{\phi}(\mathbf{z}_{t-1} | \mathbf{z}_t)$,
such that: 
\begin{equation}
\label{eq:reverse_diffusion}
\mathbf{z}_{t-1} =
\frac{1}{\sqrt{\alpha_t}} \left( \mathbf{z}_t - \frac{1-\alpha_t}{\sqrt{1 - \bar{\alpha}_t}} \, \epsilon_\phi^{\text{guide}}({\Bepsilon}, t, \mathbf{x}) \right),
\end{equation}
At the end of the reverse diffusion process, 
we compute the denoised label vector $\widehat{\mathbf{y}}_0$ from the denoised logits  
$ \mathbf{z}_0 $ at timestep zero by transforming the logits back to the probability simplex using the softmax function:
\begin{equation}
\label{eq:softmax}
\widehat{\mathbf{y}}_0 = \operatorname{softmax}\left( \mathbf{z}_0 \right).
\end{equation}
For simplicity, we can encode this denoising process starting from a time step $t$
as a function $\widehat{\mathbf{y}}_0 = g_{\bar{\phi},\bar{\theta}}(\mathbf{x},t)$,
where the notation $``\,\bar{\cdot}\,"$ denotes the stop-gradient operation, 
indicating that gradients are not back-propagated through the parameters
$\phi$ and $\theta$ in this function.

By denoising the outputs of the current prediction model $f_\theta$ on the training data
and using the denoised label vectors as the prediction targets, 
we can further refine the prediction model through the following classification loss:
\begin{equation}
\label{eq:classification_loss_g}
\mathcal{L}_{\text{cl}}(\theta) = \mathbb{E}_{\mathbf{x} \in \mathcal{D}, t \sim [0:T]} 
	\left[ \ell_{\text{CE}} \left( g_{\bar{\phi},\bar{\theta}}(\mathbf{x},t), f_\theta(\mathbf{x}) \right) \right],
\end{equation}
where $ \ell_{\text{CE}} $ denotes the cross-entropy loss between the denoised label vector produced by $g_{\bar{\phi},\bar{\theta}}$
and the prediction model's current output $ f_\theta(\mathbf{x}) $.
By further refining the prediction model with diffused prediction labels, 
we expect the prediction model can be improved to make more accurate predictions, 
which then provides better guidance to the diffusion model in subsequent iterations
within the reciprocal learning framework. 
The use of stop-gradient ensures that during the optimization of $ \theta $, gradients do not flow back through $ \bar{\theta} $ and $ \bar{\phi} $ in the diffusion process. This design isolates the update of $ \theta $ based on the refined labels without affecting the parameters used in generating these labels, 
maintaining stability in the denoising and learning process.

%%%%%%%%%%%%%%%%%%%%%%%%%%%%%%%%%%%%%%%%%%
\subsection{Reciprocal Learning Process}
The overall learning problem of our RLD model is formulated as 
a joint minimization problem over the following training objective 
by incorporating the diffusion loss, the contrastive loss
and the classification loss presented above:
\begin{equation}
\label{eq:total_loss}
	\mathcal{L}_{\text{train}}(\phi, \theta) = 
	\mathcal{L}_{\text{diff}}(\phi) + \lambda_{\text{cl}} \mathcal{L}_{\text{cl}}(\theta) + \lambda_{\text{cont}} \mathcal{L}_{\text{cont}}(\phi),
\end{equation}
where $\lambda_{\text{cl}}$ and $\lambda_{\text{cont}}$ are hyperparameters controlling the trade-off between the losses.

To learn the RLD model, we first pretrain the probabilistic prediction model $f_\theta$
on the observed noisy data $\mathcal{D}$ by minimizing a standard cross-entropy loss,
which provides the initial model parameters $\theta$ for the 
reciprocal learning process.
Then we alternatively update the diffusion model $\phi$ and the prediction model $\theta$
by minimizing the joint objective function in Eq.(\ref{eq:total_loss})
in a reciprocal manner. 
The reciprocal guidance mechanism allows the prediction model to be improved 
using the denoised labels from the diffusion model, 
while the diffusion model can also be further enhanced with the guidance provided by the refined prediction model. 
The learning process of the proposed Reciprocal Label Diffusion (RLD) method is summarized in Algorithm~\ref{alg:rld}. 

%%%%%%%%%%%%%%%%%%%%%%%%
\begin{algorithm}[t]
\caption{Reciprocal Label Diffusion (RLD)}
\label{alg:rld}
\begin{algorithmic}
   \STATE  \textbf{Input}: Noisy dataset $\mathcal{D} = \{ (\mathbf{x}_i, \widehat{\mathbf{y}}_i) \}_{i=1}^N$, number of diffusion steps $T$, hyperparameters $\lambda_{\text{cl}}$, $\lambda_{\text{cont}}$, pre-trained prediction model $f_{\theta_0}$
  \STATE \textbf{Output}:
  Trained $f_\theta$ and $\epsilon_\phi$ 
    \FOR{{iteration i = 1} {\bf to} I} 
            \STATE  Compute initial logits using Eq.~\eqref{eq:logits}
             \STATE Sample $t \sim [0:T], \mathbf{\epsilon} \sim \mathcal{N}(0,\mathbf{I})$
 
            \STATE Compute corrupt logit $\mathbf{z}_t$ using Eq.~\eqref{eq:forward_diffusion}

            \STATE Estimate denoised logits $\widehat{\mathbf{z}}_0$ using Eq.~\eqref{eq:denoised_logits}
              \STATE Compute guidance using Eq.~\eqref{eq:guidance_loss}
            \STATE Compute diffusion loss $\mathcal{L}_\text{diff}$ using Eq.~\eqref{eq:diff_loss}
            \STATE Compute $\mathbf{\mu}_\phi(\mathbf{\epsilon}, t; \mathbf{x})$ for input samples augmentations using Eq.~\eqref{eq:mu}
            \STATE Compute contrastive loss $\mathcal{L}_{\text{cont}}$ using Eq.~\eqref{eq:contrastive_loss}
            \STATE $\mathcal{L}=\mathcal{L}_\text{diff}+ \lambda_{\text{cont}}\mathcal{L}_{\text{cont}}$
              \STATE Update 
            diffusion model $\epsilon_\phi$ 
              using gradient decent.
            \STATE Sample $t \sim [0:T]$
            \STATE Compute noisy logits $\mathbf{z}_t=h_{\bar{\theta}}(\mathbf{x})$
            \STATE Compute $\widehat{\mathbf{y}}_0$ using Eq.~\eqref{eq:reverse_diffusion} and Eq.~\eqref{eq:softmax}.
              
            \item Compute classification loss $\mathcal{L}_{\text{cl}}$ using Eq.~\eqref{eq:classification_loss_g}
    
            \STATE Update 
            prediction model $f_\theta$ using gradient decent.
     
  \ENDFOR
\end{algorithmic}
\end{algorithm}

%%%%%%%%%%%%%%%%%%%%%%%%%%%%%%%%%%%%%%%%%%%%%%%%%%%%%%%%%%%%%%%%%%%%%%%%%%%%%%%

\begin{table*}[t]
\centering
\caption{Test accuracy and standard derivations (\%) of different methods on CIFAR10-IDN and CIFAR100-IDN under various IDN noise rates. Columns indicate the label noise ratio.  Bold values indicate the best performances.}
\setlength{\tabcolsep}{3pt}	
\resizebox{\textwidth}{!}{%
\begin{tabular}{l|ccccc|cccccc}
\hline
\multirow{2}{*}{{Method}} & \multicolumn{5}{c}{{IDN - CIFAR10}} & \multicolumn{5}{c}{{IDN - CIFAR100}} \\ \cline{2-11} 
 & 0.20 & 0.30 & 0.40 & 0.45 & 0.50 & 0.20 & 0.30 & 0.40 & 0.45 & 0.50 \\ \hline
CE \cite{yao2021instance} & 75.8 & 69.2 & 62.5 & 51.7 & 39.4 & 30.4 & 24.2 & 21.5 & 15.2 & 14.4 \\
Mixup \cite{zhang2017mixup} & 73.2 & 72.0 & 61.6 & 56.5 & 49.0 & 32.9 & 29.8 & 25.9 & 23.1 & 21.3 \\
Forward \cite{patrini2017making} & 74.6 & 69.8 & 60.2 & 48.8 & 46.3 & 36.4 & 33.2 & 26.8 & 21.9 & 19.3 \\
Reweight \cite{liu2015classification} & 76.2 & 70.1 & 62.6 & 51.5 & 45.5 & 36.7 & 31.9 & 28.4 & 24.1 & 20.2 \\
Decoupling \cite{malach2017decoupling} & 78.7 & 75.2 & 61.7 & 58.6 & 50.4 & 36.5 & 30.9 & 27.9 & 23.8 & 19.6 \\
Co-teaching \cite{han2020robust} & 81.0 & 78.6 & 73.4 & 71.6 & 45.9 & 38.0 & 33.4 & 28.0 & 25.6 & 24.0 \\
MentorNet \cite{jiang2018mentornet} & 81.0 & 77.2 & 71.8 & 66.2 & 47.9 & 38.9 & 34.2 & 31.9 & 27.5 & 24.2 \\
DivideMix~\cite{lidividemix}          & 94.8 & 94.6 & 94.5 & 94.1 & 93.0 & 77.1 & 76.3 & 70.8 & 57.8 & 58.6 \\
SSR~\cite{feng2022ssr}                    & 96.5 & 96.5 & 96.3 & 95.9 & 94.1 & 78.8 & 78.6 & 77.0 & 75.0 & 72.8 \\
kMEIDTM~\cite{cheng2022kmeidtm}           & 92.2 & 90.7 & 85.9 & -- & 73.7 & 69.1 & 66.7 & 63.4 & -- & 59.1 \\
InstanceGM-E~\cite{garg2024instancegme}   & -- & -- & -- & -- & -- & 79.6 & 79.4 & 79.5 & -- & \textbf{78.2} \\
HOC~\cite{zhu2021hoc}                     & 90.0\sd{0.1} & -- & 85.4\sd{0.8} & -- & -- & 67.4\sd{0.8} & -- & 61.2\sd{1.0} & -- & -- \\
CC~\cite{zhao2022cc}                      & 93.4\sd{0.1} & -- & 94.9\sd{0.0} & -- & -- & 79.6\sd{0.1} & -- & 76.5\sd{0.2} & -- & -- \\
\midrule
RLD (Ours) & \bsd{97.9}{0.1} & \bsd{97.0}{0.1} & \bsd{96.8}{0.1} & \bsd{96.2}{0.1} & \bsd{96.0}{0.2} & \bsd{80.1}{0.3} & \bsd{80.0}{0.3} & \bsd{79.6}{0.3} & \bsd{77.0}{0.2} & 75.3\sd{0.2} \\
\end{tabular}
}
\label{tab:cifar-experiment}
\vskip -0.1 in
\end{table*}

\section{Experiments}
\subsection{Experimental Setup}

\label{section:experimental-setup}
\paragraph{Datasets}
Our experiments use five datasets. CIFAR10 and CIFAR100~\cite{krizhevsky2009learning} each contain 50,000 training images and 10,000 test images. CIFAR10 contains 10 classes, while CIFAR100 contains 100 classes. Both datasets are originally clean. Following the protocol of~\cite{xia2020part}, we manually introduce instance-dependent label noise into the training sets. Animal-10N~\cite{song2019selfie} is a real-world noisy-label benchmark containing ten visually similar animal classes. It consists of 50,000 training images and 5,000 test images, with an estimated training-label noise ratio of 8\%. Food-101N~\cite{lee2018cleannet} contains 310,009 training images collected from online food images and categorized into 101 classes. The dataset has an approximate label noise ratio of 20\%. Models trained on Food-101N are evaluated on the clean test set from Food-101, which contains 25,250 images. Red Mini-ImageNet from CNWL~\cite{jiang2020beyond} contains images and labels collected from the internet under controllable label noise rates. It is designed to evaluate real-world label noise in a controlled setting. We use Red Mini-ImageNet because it provides realistic noisy-label scenarios. The dataset contains 100 classes, with 600 images per class derived from ImageNet~\cite{russakovsky2015imagenet}. Following prior studies~\cite{xu2021faster}, images are resized from $84\times84$ to $32\times32$ pixels. We evaluate noise rates of 20\%, 40\%, 60\%, and 80\%, consistent with common configurations in the literature~\cite{xu2021faster,yao2021instance}.

\paragraph{Implementation Details}
Following previous studies~\cite{cordeiro2023longremix,lv2022causality}, we use ResNet-34 for CIFAR10-IDN, ResNet-50 for CIFAR100-IDN and Food\mbox{-}101N, VGG-19 with batch normalization for Animal-10N, and PreAct ResNet-18 for the Red Mini-ImageNet dataset. All models are trained using stochastic gradient descent (SGD) with momentum 0.9, batch size 128, and L2 regularization coefficient $5\times10^{-4}$. The models are trained for 200 epochs on CIFAR10, CIFAR100, Red Mini-ImageNet, and Animal-10N. The initial learning rate is set to 0.01 and decayed to 0.001 at the midpoint of training. The warm-up phase lasts 10 epochs for CIFAR10 and 30 epochs for CIFAR100, Animal-10N, and Red Mini-ImageNet. We adopt the latent diffusion model~\cite{rombach2022ldm} and keep its parameter settings consistent with the original study. We use the same architecture for the main classifier and the diffusion encoder. We apply a DDIM schedule with $T=50$ denoising steps for all datasets. For RLD, we set $\lcont$, $\lcl$, and $\tau$ to 0.5, 1, and 0.1, respectively.

%%%%%%%%%%%%%%%%%%%%%%%%%%%%%%
\begin{table}[t]
\centering
\caption{Test accuracy and standard derivations (\%) of ANIMAL-10N. Bold values indicate the best performances.}
\begin{tabular}{l|c}
\hline
Method & Test Accuracy (\%) \\ \hline
Nested-Dropout \cite{chen2021boosting} & 81.8 \hspace{3ex}  \\
CE+Dropout \cite{chen2021boosting} & $81.3_{(0.3)}$  \\
SELFIE \cite{song2019selfie} & $81.8_{(0.1)}$ \\
PLC \cite{zhang2021learning} & $83.4_{(0.4)}$ \\
Nested-CE \cite{chen2021boosting} & $84.1_{(0.1)}$  \\
SSR+ \cite{feng2022ssr} & 88.5 \hspace{3ex}  \\
DISC~\cite{li2023disc}              & 87.1\sd{0.1} \\
SURE \cite{li2024sure} & 89.0 \hspace{3ex}  \\
InstanceGM \cite{garg2023instancegm} & 84.6 \hspace{3ex}  \\
\hline
RLD (Ours) & $\mathbf{90.4}_{(0.1)}$\\ \hline
\end{tabular}
\label{tab:animal-10n}
\end{table}

%%%%%%%%%%%%%%%%%%%%%%%%%%%%%%
\begin{table}[t]
\centering
\caption{Test accuracy and standard derivations (\%) of Food-101N. Bold values indicate the best performances.}
\begin{tabular}{l|c}
\hline
 Method & Accuracy (\%) \\ \hline
CleanNet \cite{lee2018cleannet} & 83.9 \hspace{3ex} \\
BARE \cite{patel2023adaptive} & 84.1 \hspace{3ex} \\
DeepSelf \cite{han2019deep} & 85.1 \hspace{3ex} \\
PLC \cite{zhang2021learning} & $85.2_{(0.0)}$ \\
LongReMix \cite{cordeiro2023longremix} & 87.3 \hspace{3ex} \\
 DISC~\cite{li2023disc}                   & 89.0 \\
SURE \cite{li2024sure} & 88.0 \hspace{3ex}  \\
	\hline
RLD (Ours) & $\mathbf{89.2}_{(0.2)}$ \\ \hline
\end{tabular}
\label{tab:food101-n}
\vskip -0.1 in
\end{table}

%%%%%%%%%%%%%%%%%%%%%%%%%%%%%%
\begin{table}[t]
\centering
\caption{Test accuracy and standard derivations (\%) of Red Mini-Imagenet. Columns indicate the label noise ratio. Bold values indicate the best performances.}
\setlength{\tabcolsep}{2.2pt}
\begin{tabular}{l|cccc}
\hline
{Method} & 0.2 & 0.4 & 0.6 & 0.8 \\ \hline
CE \cite{yao2021instance} & 47.4 & 42.7 & 37.3 & 29.8 \\
Mixup \cite{zhang2017mixup} & 49.1 & 46.4 & 40.6 & 33.6 \\
MentorMix \cite{jiang2020beyond} & 51.0 & 47.1 & 43.8 & 33.5 \\
FaMUS \cite{xu2021faster} & 51.4 & 48.1 & 45.1 & 35.5 \\
DivideMix \cite{lidividemix} & $51.0$ & 46.7 & 43.1 & 34.5 \\
SSR \cite{feng2022ssr} & 52.2 & 49.0 & 42.4 & 33.2 \\
\hline
RLD (Ours) & $\mathbf{54.1}_{(0.3)}$ & $\mathbf{50.1}_{(0.4)}$  &$\mathbf{45.8}_{(0.6)}$ & $\mathbf{36.1}_{(0.9)}$ \\ \hline
\end{tabular}
\label{tab:red-mini-imagenet}
\vskip -0.1 in
\end{table}
%%%%%%%%%%%%%%%%%%%%%%%%%%%%%%

\subsection{Comparison Results}
We compare RLD with representative noisy-label learning methods, including
CE \cite{yao2021instance},
Mixup \cite{zhang2017mixup},
Forward~\cite{patrini2017making}, 
Reweight \cite{liu2015classification}, 
Decoupling \cite{malach2017decoupling}, 
Co-teaching \cite{han2020robust}, 
MentorNet, \cite{jiang2018mentornet},
DivideMix \cite{lidividemix}, 
SSR~\cite{feng2022ssr}, 
Nested-Dropout \cite{chen2021boosting}, 
CE+Dropout \cite{chen2021boosting},
SELFIE \cite{song2019selfie}, 
PLC \cite{zhang2021learning}, 
Nested-CE \cite{chen2021boosting},
CleanNet \cite{lee2018cleannet},
BARE \cite{patel2023adaptive}, 
DeepSelf \cite{han2019deep},
PLC \cite{zhang2021learning}, 
LongReMix \cite{cordeiro2023longremix},
DISC~\cite{li2023disc}, SURE~\cite{li2024sure}, HOC~\cite{zhu2021hoc}, CC~\cite{zhao2022cc}, kMEIDTM~\cite{cheng2022kmeidtm}, InstanceGM~\cite{garg2023instancegm}, and InstanceGM-E~\cite{garg2024instancegme}.

Table~\ref{tab:cifar-experiment} 
presents the comparison results on CIFAR10-IDN and CIFAR100-IDN using ResNet-34 and ResNet-50 as backbone networks, respectively. On CIFAR10-IDN, RLD achieves the best performance across all noise rates. At the 0.20 noise rate, RLD obtains 97.9\% accuracy, improving over the second-best method, SSR, by 1.4 percentage points. RLD also maintains the best accuracy as the noise rate increases, reaching 96.0\% at the highest noise rate of 0.50. These results demonstrate the robustness of RLD under instance-dependent label noise. On CIFAR100-IDN, RLD achieves the best performance at noise rates 0.20, 0.30, 0.40, and 0.45, with accuracies of 80.1\%, 80.0\%, 79.6\%, and 77.0\%, respectively. At the highest noise rate of 0.50, RLD remains competitive but is outperformed by InstanceGM-E. Overall, these results show that RLD scales effectively to the more fine-grained CIFAR100 setting and maintains strong robustness across most instance-dependent noise levels.

Table~\ref{tab:animal-10n} reports the comparison results on Animal-10N using VGG-19 with batch normalization as the backbone network. RLD achieves the best test accuracy of 90.4\%, improving over the second-best method, SURE. This result demonstrates the effectiveness of RLD on real-world noisy-label data.

Table~\ref{tab:food101-n} reports the comparison results on Food-101N using ResNet-50 as the backbone network. RLD achieves the best test accuracy of 89.2\%, slightly outperforming the second-best method, DISC, by 0.2 percentage points. This result shows that RLD remains competitive on large-scale real-world noisy-label datasets.

In Table \ref{tab:red-mini-imagenet}, we report the comparative results on the Red Mini-Imagent dataset employing ResNet-18  as the backbone network. Our RLD proposed method RLD demonstrates superior performance over competing approaches on the Red Mini-Imagenet dataset across varying noise rates. Specifically, at a noise rate of 0.2, RLD improves test accuracy by approximately 1.9\% compared to the second-best method, SSR. At a noise rate of 0.4, RLD surpasses SSR by about 1.2\%, and at a noise rate of 0.6, it outperforms FaMUS by around 0.7\%. These improvements highlight RLD's effectiveness in handling moderate to high levels of instance-dependent label noise through its reciprocal guidance mechanism between the diffusion and prediction models. 

%%%%%%%%%%%%%%%%%%%%%%%%%%%%%
\subsection{Ablation Study}

\begin{table*}[t]
  \centering
  \caption{Ablation study results in terms of test accuracy and standard deviations (\%) on IDN-CIFAR100. Columns indicate the label noise ratio. Bold values indicate the best performances.}
  \label{tab:ablation}
  \setlength{\tabcolsep}{6pt}
  \begin{tabular}{lccccc}
    \toprule
    Method & 0.20 & 0.30 & 0.40 & 0.45 & 0.50 \\
    \midrule
    RLD (Ours)                & \bsd{80.1}{0.3} & \bsd{80.0}{0.3} & \bsd{79.6}{0.3} & \bsd{77.0}{0.2} & \bsd{75.3}{0.2} \\
    \quad$-$w/o diffusion     & 75.3\sd{0.8} & 74.4\sd{0.6} & 73.9\sd{0.8} & 73.1\sd{0.7} & 72.7\sd{0.9} \\
    \quad$-$w/o $\Lcont$      & 78.4\sd{0.4} & 77.9\sd{0.1} & 77.2\sd{0.3} & 76.3\sd{0.2} & 75.0\sd{0.1} \\
    \quad$-$w/o $\Lcl$        & 73.3\sd{0.3} & 75.5\sd{0.2} & 74.1\sd{0.4} & 75.1\sd{0.3} & 73.9\sd{0.2} \\
    \quad$-$w/o guidance      & 77.9\sd{0.2} & 78.4\sd{0.1} & 77.0\sd{0.2} & 76.5\sd{0.1} & 74.1\sd{0.3} \\
    \bottomrule
  \end{tabular}
\end{table*}

We conduct an ablation study to evaluate the contribution of each component in the proposed RLD framework. The study is performed on IDN-CIFAR100 under noise rates ranging from 0.20 to 0.50. As shown in Table~\ref{tab:ablation}, removing any key component leads to a noticeable performance drop across all noise levels. We evaluate four ablated variants: (1)~`$-$w/o diffusion', which removes the diffusion-based denoising component; (2)~`$-$w/o $\Lcont$', which removes the contrastive loss; (3)~`$-$w/o $\Lcl$', which removes fine-tuning of the prediction model with denoised labels; and (4)~`$-$w/o guidance', which removes the guidance mechanism during diffusion-model training. Removing the diffusion component causes a substantial accuracy drop, confirming the importance of diffusion-based label refinement. Omitting the contrastive loss also reduces accuracy, indicating that consistency across augmentations contributes to robust representation learning. Excluding the classification loss $\Lcl$ results in clear degradation, especially under higher noise rates, demonstrating the benefit of fine-tuning the prediction model with denoised labels. Finally, removing the guidance mechanism lowers performance across all noise levels, highlighting the importance of reciprocal guidance between the diffusion and prediction models.

%%%%%%%%%%%%%%%%%%%
\begin{figure}[t]
\centering
\begin{subfigure}{0.23\textwidth}
\centering
\includegraphics[width = \textwidth, height=1.2in]{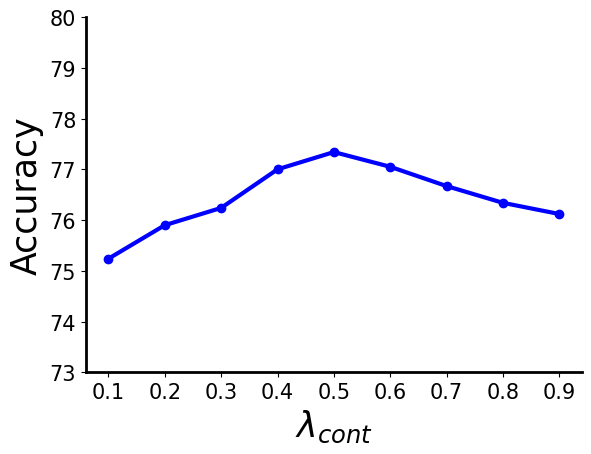}
\caption{$\lambda_{\text{cont}}$}
\end{subfigure}
\begin{subfigure}{0.23\textwidth}
\centering
\includegraphics[width = \textwidth, height=1.2in]{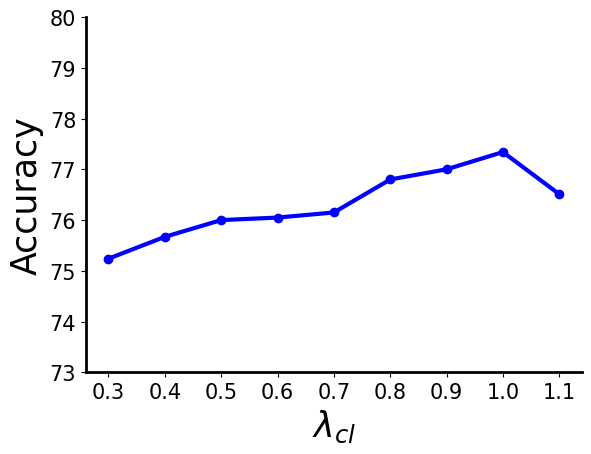}

\caption{ $\lambda_{\text{cl}}$}
\end{subfigure}

	\caption{Sensitivity analysis for two hyper-parameters  $\lambda_{\text{cont}}$, $\lambda_{\text{cl}}$, on IDN-CIFAR100 with 0.50 noise rate.}

\label{fig:hyper_sen}
 \vskip -.15in
 \end{figure}

\subsection{Hyper-parameter Sensitivity Analysis}

To understand the impact of hyperparameters on the performance of our Reciprocal Label Diffusion (RLD) framework on the IDN-CIFAR100 dataset with a noise rate of 0.50. The two hyper-parameters investigated were: (1). $\lambda_{\text{cont}}$ the trade-off coefficient associated with the contrastive denoising loss $\mathcal{L}_{\text{cont}}$. (2).$\lambda_{\text{cl}}$ which control the magnitude of the classification loss. 
The experimental results for various hyper-parameter values are shown in Figure \ref{fig:hyper_sen}. 

We observe a clear trend where the classification accuracy improves as $\lambda_{\text{cont}}$ increases from 0.1 to 0.5.  This indicates that incorporating the contrastive denoising loss with a moderate weight enhances the model's robustness by effectively enforcing consistency across different data augmentations.
However, when $\lambda_{\text{cont}}$ exceeds 0.5, a gradual decline in accuracy is observed. This suggests that overly emphasizing the contrastive loss may inadvertently overshadow the primary denoising and classification objectives, leading to suboptimal performance. 
Increasing $\lambda_{\text{cl}}$ from 0.3 to 1.0 leads to a consistent improvement in classification accuracy, reaching a peak at $\lambda_{\text{cl}} = 1.0$. This trend indicates that the classification loss $\mathcal{L}_{\text{cl}}$ contributes to refining the prediction. However, further increasing $\lambda_{\text{cl}}$ beyond 1.0 results in a decline in performance. This suggests that excessively weighting the classification loss may cause the model to overfit the denoised labels.

%%%%%%%%%%%%%%%%%%%%
\section{Conclusion}
We introduced Reciprocal Label Diffusion (RLD), a novel framework that addresses learning from noisy labels through mutual guidance between a diffusion model and a prediction model. By modeling label corruption and recovery in the logit space, RLD effectively handles instance-dependent label noise. The diffusion model, guided by the prediction model's outputs, denoises corrupted labels, while the prediction model is refined using the denoised labels from the diffusion model. This reciprocal interaction enhances the robustness and accuracy of both models.
Incorporating a contrastive denoising loss further improves model resilience by enforcing consistency across different data augmentations. Extensive experiments on benchmark datasets demonstrate that RLD outperforms state-of-the-art methods, achieving significant improvements in classification accuracy under various noise conditions.
%%%%%%%%%%%%%%%%%%%%

{
    \small
    \bibliographystyle{ieeenat_fullname}
    \bibliography{ref}
}

\end{document}